\documentclass[journal]{IEEEtran}

\usepackage{amsmath,amssymb,mathtools}
\usepackage{graphicx}
\graphicspath{{figures/}}
\usepackage{booktabs}
\usepackage{algpseudocode}
\usepackage{cite}
\usepackage{url}
\usepackage[hidelinks]{hyperref}
\hypersetup{
  pdftitle={ChronoRAG-G: Slot-Grounded Temporal Evidence Resolution With Ordered Obligations Over a Graph-Structured Context Corpus},
  pdfauthor={Shreyas Gowda S; Shivakumara Palaiahnakote; Thippeswamy G}
}

\newcounter{chronoragalgorithm}
\newsavebox{\chronoragalgbox}
\newenvironment{chronoragalgorithm}[2][!t]{%
  \refstepcounter{chronoragalgorithm}%
  \begin{figure*}[#1]
  \centering
  \footnotesize
  \setlength{\fboxsep}{7pt}%
  \begin{lrbox}{\chronoragalgbox}%
    \begin{minipage}{0.94\textwidth}%
    \textbf{Algorithm \thechronoragalgorithm. #2}\par
    \vspace{3pt}
    \hrule
    \vspace{4pt}
}{%
    \end{minipage}%
  \end{lrbox}%
  \noindent\fbox{\usebox{\chronoragalgbox}}%
  \end{figure*}
}

\title{ChronoRAG-G: Slot-Grounded Temporal Evidence Resolution With Ordered Obligations Over a Graph-Structured Context Corpus}

\author{%
\makebox[\textwidth][c]{%
\parbox[t]{0.27\textwidth}{%
\centering
Shreyas Gowda S*\\
\footnotesize
Independent Scholar, Karnataka, India\\
ORCID: \href{https://orcid.org/0009-0008-6614-1136}{0009-0008-6614-1136}\\
\href{mailto:shashishreyasgowda@gmail.com}{shashishreyasgowda@gmail.com}\\[0.2em]
*Corresponding author%
}%
\hfill
\parbox[t]{0.35\textwidth}{%
\centering
Shivakumara Palaiahnakote\\
\footnotesize
School of Science, Engineering \& Environment\\
University of Salford, Salford, UK\\
ORCID: \href{https://orcid.org/0000-0001-9026-4613}{0000-0001-9026-4613}\\
\href{mailto:S.Palaiahnakote@salford.ac.uk}{S.Palaiahnakote@salford.ac.uk}%
}%
\hfill
\parbox[t]{0.36\textwidth}{%
\centering
Thippeswamy G\\
\footnotesize
Principal and Professor, CSE, Nagarjuna College\\
of Engineering and Technology, Bangalore, India\\
ORCID: \href{https://orcid.org/0000-0001-8424-2119}{0000-0001-8424-2119}\\
\href{mailto:swamy.gangappa@gmail.com}{swamy.gangappa@gmail.com}%
}%
}%
}

\begin{document}

\maketitle

\begin{abstract}
Temporal questions fail when retrieval loses one entity, metric, or period even though the corpus contains every required fact. Pooled queries favor dominant passages, while early conflict resolution can collapse revisions, guidance, or historical values that remain valid for different periods. ChronoRAG-G converts a question into ordered evidence obligations, where each obligation names one required answer fact, and preserves a stable slot identity for that fact through retrieval, allocation, and grounding. Its Graph Temporal Context Corpus (GTCC) stores linked temporal records, stable identities, provenance, and unresolved alternatives. The graph structure organizes relational and temporal context, while the frozen path expands underfilled obligations through additional dense retrieval rather than unrestricted graph traversal. Temporal and semantic compatibility checks, slot-preserving allocation, structured generation, and a single bounded correction step then produce the answer. On 1,005 questions over 480 updated earnings-call transcripts, ChronoRAG-G reached 80.70\% audited answer accuracy (95\% Wilson confidence interval (CI): 78.14\%--83.02\%), 95.92\% strict trace-derived slot coverage (94.40\%--97.04\%), 98.66\% micro required-slot coverage (98.25\%--98.98\%), and 97.31\% hybrid evidence resolution (96.12\%--98.15\%). Strict coverage requires every required fact to resolve per question; micro coverage counts resolved facts across all required facts; hybrid resolution counts an accepted answer or a complete evidence trace. Complete traces still accompanied 167 rejected answers, locating the main remaining failure in answer construction. ChronoRAG-G treats temporal inconsistency as evidence to organize, not noise to erase before the question defines which state matters.
\end{abstract}


\section{Introduction}

Temporal question answering fails when the corpus contains every required fact but the pipeline loses one entity, metric, or period before forming the answer. A single pooled query ranks evidence against the question as a whole, so dominant passages can displace weaker facts needed by multi-part answers. Early conflict resolution can also collapse reported values, revised values, and forward guidance that remain valid for different temporal roles. ChronoRAG-G converts each question into ordered evidence obligations and preserves their slot ownership through retrieval, allocation, grounding, and finalization. ChronoRAG-G reached 80.70\% audited answer accuracy (95\% Wilson confidence interval (CI): 78.14\%--83.02\%): 811/1,005.

Financial research over earnings calls requires comparisons across companies, metrics, and periods rather than one isolated fact. A question such as ``Which firm increased revenue more from the second quarter to the third quarter?'' requires four values: two firms across two periods. Three correct values cannot support the requested comparison, even when the retrieved context appears highly relevant overall. The same failure affects due diligence, revised-guidance tracking, and audit-sensitive review because one omitted historical value can change the conclusion. The Earnings Call Temporal Question Answering (ECT-QA) benchmark formalizes this setting through temporal questions over an updated earnings-call corpus \cite{han2025ragmeetstemporalgraphs}.

Time-aware retrieval and temporal graph systems improve temporal ranking, while graph-based retrieval-augmented generation (RAG) and evaluation frameworks improve relational access and stage-level diagnosis \cite{qian2024timer4,han2025ragmeetstemporalgraphs,edge2024fromlocaltoglobal,gutierrez2025fromragtomemory,ru2024ragchecker}. The reviewed systems do not preserve an ordered identity for every requested entity--metric--period cell from question planning through final answer evaluation.

Temporal evidence carries more than one time coordinate. Valid time records when a fact applies; transaction time records when a system stores it \cite{jensen1994consensusglossary,anselma2026bitemporalpropertygraphs}. Earnings-call questions add a source-period/target-period distinction: a statement can appear in one quarter while describing another. ChronoRAG-G preserves these observations until the question supplies the temporal role needed for resolution.

ChronoRAG-G implements the Obligation-Explicit Temporal Retrieval and Allocation (OETRA) architecture. OETRA converts a question into a TaskSpec, a structured plan containing the requested operation, output shape, and ordered evidence obligations. Each obligation names one required answer fact and receives a stable slot, the runtime identity preserved across later stages. The Graph Temporal Context Corpus (GTCC) stores 67,591 linked temporal records with stable identity and provenance. Each slot retrieves its own candidates; underfilled slots receive additional candidates before compatibility, allocation, structured generation, grounding, one focused correction, and deterministic finalization.

ChronoRAG-G reached 100.00\% accuracy on the 101 new-query unanswerable cases (95\% Wilson CI: 96.34\%--100.00\%): 101/101. It reached 95.92\% strict trace-derived slot coverage (95\% Wilson CI: 94.40\%--97.04\%): 846/882. Temporal GraphRAG (TG-RAG) reached 59.74\% under the published updated-corpus partitions, 20.95 percentage points below ChronoRAG-G \cite{han2025ragmeetstemporalgraphs}. This is a result-level comparison because retrieval, prompting, and adjudication protocols differ. Complete traces accompanied 167 rejected answers, locating the main remaining limitation in answer construction.

The work makes five contributions:
\begin{enumerate}
\item \textit{Temporal evidence representation.} GTCC preserves historical and revised observations with stable record identity and provenance until the question supplies enough context for resolution.
\item \textit{Obligation-explicit planning.} OETRA converts multi-part questions into ordered evidence obligations that remain identifiable across the complete evidence path.
\item \textit{Slot-grounded retrieval and allocation.} Per-slot dense retrieval assigns each requirement its own candidate view. Logical-to-physical deduplication charges shared evidence once without removing slot ownership.
\item \textit{Grounded answer finalization.} Structured evidence references and compatibility checks connect each answer cell to evidence owned by its required slot. Bounded correction reopens only disputed cells.
\item \textit{Evidence-path evaluation.} The evaluation separates audited answer accuracy from strict trace-derived slot coverage, micro required-slot coverage, hybrid evidence resolution, and stage-level failure diagnosis.
\end{enumerate}

Section II reviews temporal question answering, temporal and graph-based retrieval, evidence-grounded generation, and bitemporal data models. Section III formalizes questions, evidence obligations, GTCC records, temporal compatibility, allocation, and grounding. Section IV describes the architecture and algorithms. Section V reports the dataset, results, evidence-resolution analysis, and published-system comparison. Sections VI and VII discuss the design boundaries, conclusions, and future work.

\section{Related Work}

\subsection{Temporal Question Answering and Temporal RAG}

Temporal question-answering benchmarks isolate different forms of time dependence. TimeBench tests ordering, arithmetic, duration, frequency, and event relations across a hierarchical temporal-reasoning taxonomy \cite{chu2024timebench}. PAT-Questions targets present-anchored questions whose answers change as the present moves, while ChronoQA covers absolute, aggregate, and relative temporal questions over a multi-year news corpus \cite{meem2024patquestions,chen2025questionansweringdataset}. ECT-QA evaluates specific and abstract questions over an earnings-call corpus before and after corpus updates \cite{han2025ragmeetstemporalgraphs}. None defines a cross-stage identity contract for the individual facts that a multi-cell answer requires.

Temporal retrieval methods place time inside evidence selection rather than leaving temporal interpretation entirely to the answer model. Time-sensitive RAG trains retrieval against semantic and temporal relevance, while TimeR4 exposes temporal constraints through a retrieve--rewrite--retrieve--rerank sequence over temporal knowledge graphs \cite{wu2024timesensitive,qian2024timer4}. MRAG, a modular retrieval framework, separates question content from its temporal constraint and ranks fine-grained evidence through distinct semantic and temporal scores \cite{zhang2025mrag}. TempAgent applies temporal constraints during agentic knowledge-graph retrieval \cite{hu2025timeawarereact}, while Abdallah et al. \cite{abdallah2025tempretriever} encode query timestamps and document dates inside dense retrieval representations. These methods improve temporal ranking, but they do not preserve ordered ownership between each requested answer cell and the evidence selected for it.

Diachronic question answering requires evidence that remains coherent across an interval rather than at one timestamp. Lau et al. \cite{lau2025readingbetweentimelines} separate the subject of a question from its temporal window, then retrieve evidence that covers the requested range. Their Analytical Diachronic Question Answering Benchmark evaluates longitudinal analysis over financial news. Range coverage does not establish whether every entity--metric--period operand required by the answer received separate support.

TG-RAG represents an evolving corpus through a temporal knowledge graph and a hierarchical time graph \cite{han2025ragmeetstemporalgraphs}. It retrieves a subgraph within the semantic and temporal scope of the question and supports incremental corpus updates. Its ECT-QA comparison includes NaiveRAG and question-decomposition RAG (QD-RAG), where QD-RAG decomposes a question into subqueries before aggregating retrieved passages. TG-RAG provides the closest published comparison, but it does not carry a stable ordered identifier for every required answer cell through retrieval, allocation, grounding, and final evaluation.

\subsection{Graph-Based and Structured Retrieval}

Graph-based RAG represents corpus structure through entities, relations, communities, or associative links. GraphRAG builds an entity graph and community summaries for corpus-level questions, while LightRAG combines graph indexing with low-level and high-level retrieval \cite{edge2024fromlocaltoglobal,guo2024lightrag}. HippoRAG combines a knowledge graph with Personalized PageRank for associative retrieval; HippoRAG 2 adds deeper passage integration and stronger online use of a large language model (LLM) \cite{gutierrez2024hipporag,gutierrez2025fromragtomemory}. These systems recover relational and corpus-level context, but they do not enforce complete coverage of an ordered set of temporal answer requirements.

Graph retrieval can also constrain the structure of retrieved evidence. PathRAG retrieves selected relational paths and removes redundant graph content before prompt construction \cite{chen2025pathrag}. DyG-RAG represents time-anchored event units, connects related events, and retrieves temporally ordered event sequences \cite{sun2025dygrag}. Both systems make graph structure part of retrieval rather than treating records as independent chunks. Neither guarantees compatible evidence for every required output cell or preserves separate logical ownership when one record supports several cells.

ChronoRAG-G uses graph-structured records to retain stable identity, relation fields, temporal metadata, and provenance. Retrieval begins from ordered answer obligations rather than graph topology alone. Each obligation receives a separate candidate pool, while shared records retain every logical owner after physical deduplication. Its distinction from graph RAG lies in the evidence contract: graph structure organizes the corpus, while ordered obligations determine the evidence that the answer must contain.

\subsection{Evidence Grounding, Verification, and RAG Evaluation}

Retrieval success and answer success require separate measurement. RAGChecker extracts claims and reports diagnostic metrics for retrieval and generation, while ARES, an automated evaluation framework for retrieval-augmented generation systems, evaluates context relevance, answer faithfulness, and answer relevance \cite{ru2024ragchecker,saadfalcon2024ares}. RAGTruth provides case-level and word-level annotations across question answering, summarization, and data-to-text generation, showing that retrieved context does not prevent unsupported or contradictory output \cite{niu2024ragtruth}. These frameworks diagnose failures after generation, but they do not make evidence ownership an execution-time constraint.

ChronoRAG-G binds each answer cell to evidence registered under its required slot. Grounding checks whether a reference exists, belongs to the slot, supports the value, and matches the required basis and scope. A disputed cell can reopen once without regenerating supported cells. Post-hoc evaluation frameworks can score the resulting answer, but they do not provide this slot-level control during answer construction.

\subsection{Valid Time, Transaction Time, and Bitemporal Models}

Temporal databases separate when a fact applies from when a system records it. Jensen et al. \cite{jensen1994consensusglossary} define these dimensions as valid time and transaction time; a bitemporal relation carries both. This separation preserves historical database states when later information corrects or revises an earlier record. Database semantics identify the temporal dimensions, but they do not infer the evidence requirements of a natural-language question.

Anselma et al. \cite{anselma2026bitemporalpropertygraphs} extend the AeonG property-graph model with valid time and transaction time. Their design adds bitemporal graph semantics and query-language support while retaining graph relations across both temporal dimensions. The query already states the temporal condition that the database must execute. It does not convert an unrestricted question into separately grounded entity--metric--period obligations.

GTCC carries valid-time and transaction/source-time information across 67,591 temporal records. Valid time states when an observation applies, while transaction/source time anchors the corpus state and document context in which the observation was recorded. Question-time resolution combines these dimensions with the requested period, temporal role, and target semantics, allowing reported results, guidance, revisions, and historical values to remain distinct. Database-first bitemporal systems do not infer these conditions from language or bind the resolved records to ordered answer obligations.

\subsection{Synthesis and Unresolved Problem}

Temporal RAG improves time-aware selection. Graph RAG exposes relations and connected evidence. Bitemporal models preserve fact validity and recorded history. Grounding frameworks distinguish supported output from unsupported generation. These capabilities remain incomplete when a question requires several atomic facts and no mechanism preserves each fact's identity across every stage.

ChronoRAG-G begins with the answer structure rather than the retrieval unit. It converts the question into ordered evidence obligations before retrieving evidence. Each obligation controls its candidate pool, temporal checks, prompt allocation, and evidence references. Shared records can serve several obligations without merging their identities. This makes evidence completeness a measurable system property before final answer correctness is judged.

\section{Problem Formulation}

A temporal question is not resolved when a system retrieves passages related to its wording. It is resolved when every required answer cell has compatible evidence and the final answer uses that evidence under the requested operation and output structure. When these stages share one undifferentiated scoring function, a failure at one stage cannot be diagnosed or corrected independently. We separate planning, retrieval, compatibility, ordering, resolution, allocation, and grounding so that each failure has a distinct contract.

\subsection{Questions, TaskSpecs, and Evidence Obligations}

A multi-part question cannot be represented safely as one undivided retrieval intent. A comparison may require several entities across several periods, while an enumeration may require every member of a requested set. If the system does not identify these requirements before retrieval, it cannot determine whether the evidence set is complete.

Let $\mathcal{Q}$ denote the set of natural-language temporal questions and let $q\in\mathcal{Q}$ denote one question. ChronoRAG-G converts $q$ into a TaskSpec:
\begin{equation}
\label{eq:taskspec}
\mathcal{T}(q)=
\left(
o_q,
\omega_q,
P(q)
\right),
\end{equation}
where $o_q$ is the requested operation, $\omega_q$ is the required output structure, and $P(q)$ is an ordered evidence plan. The operation may specify direct extraction, enumeration, comparison, aggregation, or an unanswerable decision. The output structure states how the resolved values must appear in the final answer.

The ordered plan is
\begin{equation}
\label{eq:ordered-plan}
P(q)=
[E_1,E_2,\ldots,E_{n_q}],
\end{equation}
where $n_q$ is the number of atomic facts required by the answer. Each element $E_i$ is an \emph{evidence obligation}:
\begin{equation}
\label{eq:evidence-obligation}
E_i=
\left(
e_i,
m_i,
I_i,
\tau_i,
\kappa_i,
\nu_i
\right).
\end{equation}
Here, $e_i$ is the required entity and $m_i$ is the metric or property. The interval $I_i=[t_i^{-},t_i^{+}]$ states the requested period. The temporal role $\tau_i$ distinguishes reported results, historical states, forward guidance, and other temporal uses. The target kind $\kappa_i$ states the type of temporal object required, while $\nu_i$ contains value constraints and normalization information such as unit, scale, basis, or categorical form.

An evidence obligation defines the fact that must be supported. Its \emph{slot} is the stable runtime address assigned to that obligation:
\begin{equation}
\label{eq:slot}
S_i=(i,E_i).
\end{equation}
The obligation carries the semantic requirement. The slot preserves its identity through retrieval, allocation, answer construction, and evaluation. ChronoRAG-G keeps the order in \eqref{eq:ordered-plan} fixed because comparisons and enumerations depend on the correspondence between requested operands and output positions.

A cell is a required output position. An operand is a cell used by a comparison or aggregation. An answer component is the generated value, evidence references, and status returned for one slot.

A question is \emph{slot-bearing} when $n_q>0$. It requires at least one evidence-backed answer component. A question is \emph{slotless} when $n_q=0$, such as a validated terminal or out-of-corpus case. Slotless questions follow an answer-level decision contract and do not enter slot-coverage denominators.

\subsection{Graph Temporal Context Corpus Record Model}

Free-text chunks do not preserve enough structure for temporal resolution. Two passages may contain the same entity, metric, and number while referring to different periods, bases, or statement roles. Merging them into one canonical fact can remove the observation required by a later question.

Let
\begin{equation}
\label{eq:corpus}
\mathcal{C}=
\{c_1,c_2,\ldots,c_N\},
\end{equation}
denote the Graph Temporal Context Corpus, where $N=67{,}591$ in the evaluated corpus. The main-paper record abstraction is
\begin{equation}
\label{eq:record}
\begin{split}
c_j =
\bigl(
&\iota_j,
d_j,
\ell_j,
s_j,
p_j,
w_j,\\
&V_j,
t_j^{s},
g_j,
\pi_j
\bigr).
\end{split}
\end{equation}
The stable identifier (ID) $\iota_j$ gives each record a deterministic identity. The document identifier $d_j$ connects the record to its source, and $\ell_j$ contains its retrieval text. The fields $s_j$, $p_j$, and $w_j$ represent the subject, property, and observed value. The relation field $g_j$ stores links to connected records, while $\pi_j$ carries provenance, basis, scope, field-presence indicators, and associated metadata.

The valid-time interval is
\begin{equation}
\label{eq:valid-time}
V_j=[v_j^{-},v_j^{+}],
\end{equation}
and states when the observation applies. The transaction or source-time coordinate $t_j^{s}$ records when the source observation entered the corpus history. These dimensions follow the valid-time and transaction-time distinction established in temporal database research \cite{jensen1994consensusglossary}.

Valid time and source time answer different questions. A statement issued during the second quarter may describe a third-quarter target. In that case, $t_j^{s}$ anchors the statement, while $V_j$ identifies the period to which its value applies. Source time alone cannot establish target-period compatibility.

The source period records when the statement was made. The target period records the period described by its value. The requested period is $I_i$, the interval named by the question.

GTCC construction performs structural normalization before retrieval. It parses documents, assigns stable identities, records temporal coordinates, normalizes fields, and retains provenance. It keeps reported values, revisions, historical observations, and guidance as distinct records until the question defines which temporal role matters. Premature semantic resolution would remove valid alternatives before the question defines which temporal role selects among them.

Equation~\eqref{eq:record} contains the record fields required by the main-paper formulation. The public release artifact documents the remaining serialization, relation, validation, and field-presence fields.

\subsection{Slot-Conditioned Retrieval Representation}

One pooled query ranks every record against the question as a whole. Dominant entities and repeated metrics can occupy the highest positions while a weaker but required answer cell receives no candidate. ChronoRAG-G retrieves against each obligation separately.

The query-side representation for slot $S_i$ is
\begin{equation}
\label{eq:slot-query}
u_i=g(q,E_i),
\end{equation}
where $g$ combines the original question with the entity, metric, interval, temporal role, target kind, and value constraints of $E_i$. The output $u_i$ remains tied to one required answer cell rather than the complete question alone.

Each corpus record receives a retrieval representation
\begin{equation}
\label{eq:record-repr}
r_j=h(c_j),
\end{equation}
where $h$ serializes the record fields used by dense retrieval. The serialization retains the context required to distinguish entity, property, value, and temporal meaning.

Let $f_{\theta}$ denote the embedding function. Query and record embeddings are
\begin{equation}
\label{eq:embeddings}
\mathbf{v}_i=f_{\theta}(u_i),
\qquad
\mathbf{x}_j=f_{\theta}(r_j).
\end{equation}
Their normalized forms are
\begin{equation}
\label{eq:normalized-embeddings}
\widehat{\mathbf{v}}_i=
\frac{\mathbf{v}_i}
{\lVert\mathbf{v}_i\rVert_2},
\qquad
\widehat{\mathbf{x}}_j=
\frac{\mathbf{x}_j}
{\lVert\mathbf{x}_j\rVert_2}.
\end{equation}

Dense relevance between record $c_j$ and obligation $E_i$ is
\begin{equation}
\label{eq:dense-relevance}
\rho(c_j,E_i)=
\widehat{\mathbf{v}}_i^{\top}
\widehat{\mathbf{x}}_j.
\end{equation}
The frozen implementation uses exact normalized dense scoring over 67,591 validated record vectors. Dense relevance measures representational similarity. It does not establish that a candidate has the correct entity, period, temporal role, basis, or scope.

Initial retrieval produces a slot-local candidate set $C_i^{(0)}$. When the initial set does not supply sufficient compatible evidence, bounded weak-slot expansion produces additional sets $C_i^{(1)},\ldots,C_i^{(r_i)}$. The merged set is
\begin{equation}
\label{eq:merged-candidates}
\widetilde{C}_i =
\operatorname{MergeDedup}
\left(
C_i^{(0)},
C_i^{(1)},
\ldots,
C_i^{(r_i)}
\right),
\end{equation}
where $r_i$ is bounded. Merge and deduplication use the stable record identity $\iota_j$ within each slot. The same physical record may remain under several slots because each occurrence represents a separate logical support relation.

A candidate view is the ranked top-$k$ output for one slot and one retrieval round. $C_i^{(r)}$ is the candidate set returned by round $r$. $\widetilde{C}_i$ is the merged candidate pool used by compatibility and resolution.

\subsection{Semantic and Temporal Compatibility}

A semantically similar record can share an entity, metric, and number with an obligation while carrying the wrong temporal role. Guidance issued in the second quarter for a third-quarter target and a reported third-quarter result may receive similar dense scores. Compatibility checks reject a temporal object that does not satisfy the obligation.

For $c_j\in\widetilde{C}_i$, define
\begin{equation}
\label{eq:compatibility-product}
\begin{split}
\chi_i(c_j)=
&\chi_{\mathrm{subj}}
\chi_{\mathrm{prop}}
\chi_{\mathrm{basis}}
\chi_{\mathrm{scope}}\\
&{}\cdot{}
\chi_{\mathrm{role}}
\chi_{\mathrm{time}}
\chi_{\mathrm{signal}},
\end{split}
\end{equation}
where every factor is evaluated against $E_i$. Each factor is binary. Therefore, $\chi_i(c_j)=1$ only when all seven conditions hold simultaneously.

Subject compatibility checks the requested entity. Property compatibility checks the requested metric or relation. Basis and scope compatibility distinguish values that differ by accounting basis, unit, geographic scope, segment, or aggregation level. Role compatibility checks whether the candidate represents the required temporal use. Signal compatibility verifies that the record contains the value or statement type required by the obligation.

Reported results use valid-time overlap:
\begin{equation}
\label{eq:reported-compatible}
\operatorname{ReportedCompatible}(c_j,E_i)=
\mathbf{1}
\left[
V_j\cap I_i\neq\varnothing
\right].
\end{equation}

When the obligation requires one exact period, the stricter predicate is
\begin{equation}
\label{eq:exact-period}
\operatorname{ExactPeriod}(c_j,E_i)=
\mathbf{1}
\left[
V_j=I_i
\right].
\end{equation}

The exact-period request indicator is
\begin{equation}
\label{eq:exact-requested}
\operatorname{ExactRequested}(E_i)\in\{0,1\}.
\end{equation}

Forward-looking evidence requires role and target agreement rather than source-period proximity. Its compatibility predicate is
\begin{equation}
\label{eq:target-compatible}
\begin{aligned}
&\operatorname{TargetCompatible}(c_j,E_i)\\
&\quad =
\mathbf{1}
\left[
\begin{aligned}
&\operatorname{Role}(c_j)=\tau_i\\
&{}\land{}
\operatorname{KindMatch}(c_j,\kappa_i)=1\\
&{}\land{}
\operatorname{PeriodMatch}(V_j,I_i)=1
\end{aligned}
\right].
\end{aligned}
\end{equation}

$\operatorname{KindMatch}$ verifies that the record represents the required target type, such as guidance rather than a reported result. $\operatorname{PeriodMatch}$ compares the target interval with the requested interval at the available temporal precision. Missing temporal metadata remains distinct from confirmed incompatibility.

The obligation selects the temporal predicate:
\begin{equation}
\label{eq:temporal-compatible}
\begin{aligned}
&\operatorname{TemporalCompatible}(c_j,E_i)\\
&\quad =
\begin{cases}
\begin{aligned}[t]
&\operatorname{ExactPeriod}(c_j,E_i),\\
&\tau_i=\text{reported}\land{}\\
&\operatorname{ExactRequested}(E_i)=1,
\end{aligned}\\
\begin{aligned}[t]
&\operatorname{ReportedCompatible}(c_j,E_i),\\
&\tau_i=\text{reported},
\end{aligned}\\
\begin{aligned}[t]
&\operatorname{TargetCompatible}(c_j,E_i),\\
&\tau_i=\text{forward target},
\end{aligned}\\
\begin{aligned}[t]
&\operatorname{RolePeriodCompatible}(c_j,E_i),\\
&\text{otherwise}.
\end{aligned}
\end{cases}
\end{aligned}
\end{equation}

This separation keeps temporal meaning outside the embedding score. A guidance value and a reported value may share an entity, metric, and number while remaining incompatible evidence.

\subsection{Deterministic Candidate Ordering}

Dense similarity and compatibility answer different questions. Dense similarity asks whether the candidate resembles the retrieval request; compatibility asks whether the candidate can support the required answer cell. Combining both signals into one opaque score would hide why one candidate outranked another.

For compatibility criterion $\ell$, let
\begin{equation}
\label{eq:compatibility-penalty}
\gamma_{\ell}(c_j,E_i)\in\mathbb{N}_0,
\end{equation}
denote its penalty, where smaller values receive preference. The formal ordering requires
\begin{equation}
\label{eq:penalty-ordering}
\gamma_{\ell}^{\mathrm{compatible}}
<
\gamma_{\ell}^{\mathrm{unresolved}}
<
\gamma_{\ell}^{\mathrm{incompatible}}.
\end{equation}
This relation keeps missing metadata between confirmed compatibility and confirmed incompatibility. The exact magnitudes do not change the lexicographic contract.

Let $p$ be the number of compatibility criteria.

The candidate-ordering key is
\begin{equation}
\label{eq:candidate-key}
K(c_j,E_i)=
\left(
\gamma_1(c_j,E_i),
\ldots,
\gamma_p(c_j,E_i),
-\rho(c_j,E_i),
\iota_j
\right).
\end{equation}

ChronoRAG-G sorts candidates in ascending lexicographic order. Compatibility penalties take precedence over dense similarity, so a highly similar but temporally incompatible record cannot outrank a compatible record solely through embedding score. The stable identifier $\iota_j$ resolves exact ties and makes the output deterministic.

This ordering does not use a learned reranker. The design keeps semantic similarity and rule-governed compatibility separate, so the trace can record whether a candidate won through text similarity, temporal fit, or both.

\subsection{Evidence Resolution and Trace Completeness}

A comparison with one missing operand cannot be completed, regardless of the quality of the other operands. The same rule applies to an enumeration that omits one required member. Evidence resolution requires complete slot coverage rather than high average relevance.

The resolved evidence set for slot $S_i$ is
\begin{equation}
\label{eq:resolved-evidence}
\begin{split}
R_i =
\bigl\{
c_j\in\widetilde{C}_i:
&\operatorname{SubjectCompatible}(c_j,E_i)=1\\
&{}\land{}
\operatorname{PropertyCompatible}(c_j,E_i)=1\\
&{}\land{}
\operatorname{RoleCompatible}(c_j,E_i)=1\\
&{}\land{}
\operatorname{TemporalCompatible}(c_j,E_i)=1\\
&{}\land{}
\operatorname{BasisCompatible}(c_j,E_i)=1\\
&{}\land{}
\operatorname{ScopeCompatible}(c_j,E_i)=1\\
&{}\land{}
\operatorname{SignalPresent}(c_j,E_i)=1
\bigr\}.
\end{split}
\end{equation}

A slot resolves when at least one compatible record remains:
\begin{equation}
\label{eq:slot-resolved}
\delta_i=
\mathbf{1}
[R_i\neq\varnothing].
\end{equation}

For a slot-bearing question, strict trace completeness is
\begin{equation}
\label{eq:trace-complete}
\operatorname{TraceComplete}(q)=
\prod_{i=1}^{n_q}\delta_i,
\qquad n_q>0.
\end{equation}

The product equals one only when every evidence obligation resolves. A single unresolved slot sets the product to zero because the required answer structure cannot be completed without that operand.

$\operatorname{TraceComplete}$ is defined only for slot-bearing questions. For slotless questions, correctness is measured through the answer-level acceptance predicate; these questions do not enter slot-coverage denominators.

\subsection{Slot-Preserving Evidence Allocation}

Compatible evidence can still disappear before generation when the rendered prompt has a fixed budget. A globally ranked prompt can spend that budget on one dominant slot and leave a lower-scoring obligation without evidence. ChronoRAG-G protects each feasible slot, defined as a slot with at least one compatible record, before allocating extra context.

Let
\begin{equation}
\label{eq:logical-allocation}
a_{ij}\in\{0,1\},
\end{equation}
indicate that slot $S_i$ logically receives record $c_j$, and let
\begin{equation}
\label{eq:physical-allocation}
y_j\in\{0,1\},
\end{equation}
indicate that the physical record $c_j$ appears in the rendered evidence context. A slot may allocate only a record already resolved as compatible for that slot:
\begin{equation}
\label{eq:allocation-eligibility}
a_{ij}\leq \mathbf{1}[c_j\in R_i].
\end{equation}
Their physical connection is
\begin{equation}
\label{eq:logical-implies-physical}
a_{ij}\leq y_j.
\end{equation}
If any slot uses a record, the physical record must appear in the prompt. The same physical record may support several logical slots. Physical-record ownership is also constrained by
\begin{equation}
\label{eq:physical-implies-logical}
y_j\leq \sum_i a_{ij}.
\end{equation}
A physical record appears in the prompt only when at least one logical slot owns it.

Let $\mathbf{A}=(a_{ij})$ and $\mathbf{y}=(y_j)$ collect the logical and physical allocation decisions. Let $\psi_{ij}$ denote the allocation utility of candidate $c_j$ for slot $S_i$. The allocation objective is
\begin{equation}
\label{eq:allocation-objective}
\max_{\mathbf{A},\mathbf{y}}
\sum_{i=1}^{n_q}
\sum_j
a_{ij}\psi_{ij}.
\end{equation}

Let
\begin{equation}
\label{eq:feasible-slots}
\mathcal{F}(q)=
\{i:R_i\neq\varnothing\},
\end{equation}
denote the set of feasible slots, meaning slots for which at least one compatible record was found. Protected coverage applies only to feasible slots because prompt allocation cannot resolve a slot whose candidate set contains no compatible evidence.

The protected coverage constraint is
\begin{equation}
\label{eq:protected-coverage}
\sum_j a_{ij}
\geq
\mu_i,
\qquad
i\in\mathcal{F}(q),
\end{equation}
where $\mu_i$ is the protected minimum for slot $S_i$. The protected minimum is feasible when
\begin{equation}
\label{eq:protected-minimum-feasibility}
1\leq \mu_i\leq |R_i|,
\qquad i\in\mathcal{F}(q).
\end{equation}
If the physical budget cannot satisfy every protected minimum, allocation returns a controlled budget failure before answer generation.

The physical rendering budget is
\begin{equation}
\label{eq:physical-budget}
\sum_j y_jb_j
\leq
B,
\end{equation}
where $b_j$ is the rendered size of record $c_j$ and $B$ is the total prompt budget. Equation~\eqref{eq:physical-budget} charges a shared physical record once even when several slots use it.

The optimization form states the allocation objective. The implementation realizes this contract through deterministic two-phase allocation rather than solving the general integer program. The first phase assigns a protected minimum to each feasible slot through round-robin selection. The second phase spends the remaining budget according to unresolved evidence need and candidate order.

The logical registry is
\begin{equation}
\label{eq:logical-registry}
\mathcal{L}=
\{(S_i,c_j):a_{ij}=1\},
\end{equation}
while the physical evidence set is
\begin{equation}
\label{eq:physical-set}
\mathcal{P}=
\{c_j:y_j=1\}.
\end{equation}

For each physical record,
\begin{equation}
\label{eq:supports}
\operatorname{Supports}(c_j)=
\{S_i:(S_i,c_j)\in\mathcal{L}\}.
\end{equation}

A shared record may support several obligations, so
\begin{equation}
\label{eq:physical-logical-cardinality}
|\mathcal{P}|
\leq
|\mathcal{L}|.
\end{equation}

Physical deduplication removes repeated prompt text. The logical registry retains every slot--record relation required by grounding.

\subsection{Structured Answers and Grounding}

A generated value can appear grounded while citing evidence assigned to the wrong obligation. Without slot-level reference checks, the answer for $S_i$ could cite a record allocated only to $S_j$. ChronoRAG-G validates both evidence content and evidence ownership.

Let $m$ be the number of answer components. Let the structured answer be
\begin{equation}
\label{eq:structured-answer}
A(q)=
[\alpha_1,\alpha_2,\ldots,\alpha_m],
\end{equation}
where each answer component is
\begin{equation}
\label{eq:answer-component}
\alpha_{\ell}=
\left(
i_{\ell},
\widehat{w}_{\ell},
Z_{\ell},
\sigma_{\ell}
\right).
\end{equation}
The index $i_{\ell}$ identifies the slot answered by the component. The value $\widehat{w}_{\ell}$ is the generated numeric, categorical, or textual answer. The set $Z_{\ell}$ contains stable record identifiers for evidence references, while $\sigma_{\ell}$ records a supported, unavailable, ambiguous, or disputed status.

The evidence identifiers allowed for slot $S_i$ are
\begin{equation}
\label{eq:allowed-ids}
\operatorname{AllowedIDs}(S_i)
=
\{\iota_j:(S_i,c_j)\in\mathcal{L}\}.
\end{equation}

Reference validity is
\begin{equation}
\label{eq:refs-valid}
\operatorname{RefsValid}(\alpha_{\ell})
=
\mathbf{1}
\left[
Z_\ell\subseteq
\operatorname{AllowedIDs}(S_{i_\ell})
\right].
\end{equation}

A component cannot cite evidence allocated only to another slot. This rule blocks cross-slot evidence substitution after generation.

Value support uses explicit type-dependent checks:
\begin{equation}
\label{eq:compatible-value}
\begin{aligned}
&\operatorname{CompatibleValue}
\left(
\widehat{w}_{\ell},
Z_{\ell},
E_{i_{\ell}}
\right)\\
&\quad =
\begin{cases}
\begin{aligned}[t]
&\operatorname{NumericMatch}
\left(
\widehat{w}_{\ell},
Z_{\ell},
\nu_{i_{\ell}}
\right),\\
&\operatorname{ValueType}(E_{i_{\ell}})
=\text{numeric},
\end{aligned}\\[3pt]
\begin{aligned}[t]
&\operatorname{CategoryMatch}
\left(
\widehat{w}_{\ell},
Z_{\ell}
\right),\\
&\operatorname{ValueType}(E_{i_{\ell}})
=\text{categorical},
\end{aligned}\\[3pt]
\begin{aligned}[t]
&\operatorname{TextSupport}
\left(
\widehat{w}_{\ell},
Z_{\ell}
\right),\\
&\operatorname{ValueType}(E_{i_{\ell}})
=\text{textual}.
\end{aligned}
\end{cases}
\end{aligned}
\end{equation}

$\operatorname{NumericMatch}$ compares values after applying the unit, scale, basis, and normalization constraints in $\nu_i$. $\operatorname{CategoryMatch}$ checks exact or canonical category agreement. $\operatorname{TextSupport}$ checks whether the cited evidence supports the generated textual claim.

$\operatorname{SlotOwned}(\alpha_\ell)$ is true when every identifier in $Z_\ell$ resolves through $\mathcal{L}$ to $S_{i_\ell}$. $\operatorname{BasisCompatible}(\alpha_\ell)$ and $\operatorname{ScopeCompatible}(\alpha_\ell)$ apply the obligation's basis and scope constraints to the component and its cited evidence.

The grounding predicate is
\begin{equation}
\label{eq:grounding-predicate}
G_{\ell}=
\mathbf{1}
\left[
\begin{aligned}
&\operatorname{RefsValid}(\alpha_{\ell})\\
&{}\land{}
\operatorname{SlotOwned}(\alpha_{\ell})\\
&{}\land{}
\operatorname{CompatibleValue}
\left(
\widehat{w}_{\ell},
Z_{\ell},
E_{i_{\ell}}
\right)\\
&{}\land{}
\operatorname{BasisCompatible}(\alpha_{\ell})\\
&{}\land{}
\operatorname{ScopeCompatible}(\alpha_{\ell})
\end{aligned}
\right].
\end{equation}

The answer must also satisfy the operation and output structure carried by the TaskSpec:
\begin{equation}
\label{eq:task-conformant}
\begin{aligned}
&\operatorname{TaskConformant}(A(q),\mathcal{T}(q))\\
&\quad =
\mathbf{1}
\left[
\begin{aligned}
&\operatorname{OperationSatisfied}(A(q),o_q)\\
&{}\land{}
\operatorname{ShapeSatisfied}(A(q),\omega_q)
\end{aligned}
\right].
\end{aligned}
\end{equation}

$\operatorname{OperationSatisfied}$ checks that the answer performs the requested extraction, enumeration, comparison, aggregation, or unanswerable decision. $\operatorname{ShapeSatisfied}$ checks that the final structure contains the required answer components in the form specified by $\omega_q$. Equation~\eqref{eq:task-conformant} connects the complete answer to the TaskSpec defined in \eqref{eq:taskspec}.

Strict support for a slot-bearing answer is
\begin{equation}
\label{eq:strict-support}
\begin{aligned}
&\operatorname{StrictSupported}(A(q),q)\\
&\quad =
\mathbf{1}
\left[
\begin{aligned}
&\operatorname{TaskConformant}
\left(A(q),\mathcal{T}(q)\right)=1\\
&{}\land{}
\bigwedge_{i=1}^{n_q}
\exists\,\alpha_{\ell}:
i_{\ell}=i
\land
G_{\ell}=1
\end{aligned}
\right].
\end{aligned}
\end{equation}

A disputed component may enter one bounded correction step. Supported components remain fixed, so correction cannot discard evidence-backed cells while repairing another cell. Components that remain unsupported receive a deterministic unavailable or ambiguous status rather than an ungrounded value.

ChronoRAG-G must resolve every $E_i$, allocate compatible evidence under $B$, and produce an answer whose components remain grounded in their owning slots. Equations~\eqref{eq:trace-complete} and~\eqref{eq:strict-support} separate the two success conditions: complete evidence resolution and complete supported answer construction. Section IV describes the architecture and algorithms that realize each of these contracts in the evaluated system.

\section{Proposed Methodology}

ChronoRAG-G implements the OETRA architecture defined in Section III. The method keeps planning, retrieval, compatibility, allocation, and grounding as separate execution contracts. A failure therefore remains attached to the stage that produced it instead of disappearing inside one combined score. The evaluated path starts with a natural-language question and ends with a grounded answer, an evidence registry, and a slot-level execution trace.

\subsection{Global Architecture}

\begin{figure*}[t]
  \centering
  \includegraphics[width=\textwidth]{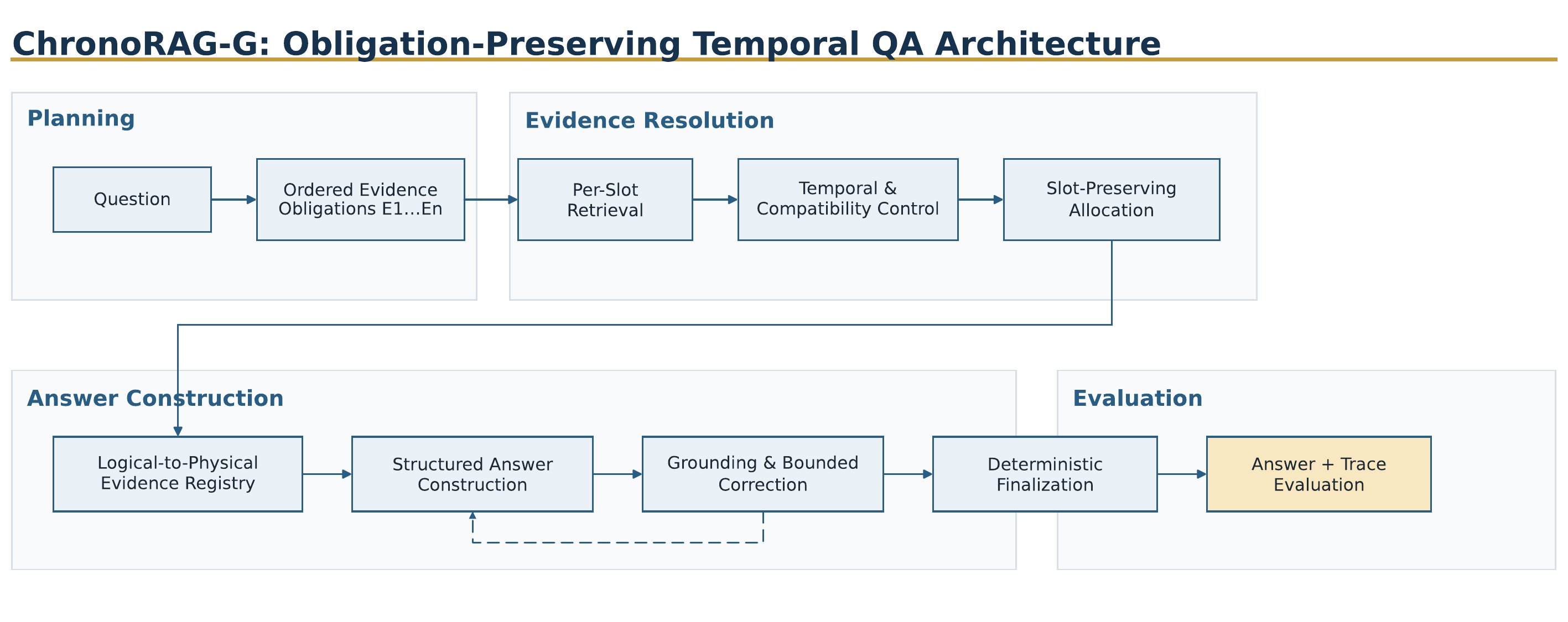}
  \caption{ChronoRAG-G execution path. A question becomes an ordered TaskSpec, each required slot retrieves and resolves candidates from GTCC, slot-preserving allocation builds a physically deduplicated evidence context, and grounded answer construction produces the final answer and trace. A dashed return path marks the single bounded correction for disputed answer components. QA denotes question answering.}
  \label{fig:oetra-global-architecture}
\end{figure*}

Fig.~\ref{fig:oetra-global-architecture} shows the complete execution path. The input is a temporal question $q$. The output is a grounded answer, a validated terminal decision, or a controlled stage-specific failure. The central decision is whether every evidence obligation in the TaskSpec receives compatible evidence and whether the final answer uses only evidence owned by that obligation.

The planning stage implements Equations~\eqref{eq:taskspec}--\eqref{eq:slot}. GTCC supplies the temporal records defined in Equations~\eqref{eq:corpus}--\eqref{eq:valid-time}. Slot-conditioned retrieval implements Equations~\eqref{eq:slot-query}--\eqref{eq:merged-candidates}, compatibility and ordering implement Equations~\eqref{eq:compatibility-product}--\eqref{eq:candidate-key}, and evidence resolution implements Equations~\eqref{eq:resolved-evidence}--\eqref{eq:trace-complete}. Allocation follows Equations~\eqref{eq:logical-allocation}--\eqref{eq:physical-logical-cardinality}, while structured answering and grounding follow Equations~\eqref{eq:structured-answer}--\eqref{eq:strict-support}.

OETRA preserves the identity of each required answer cell across the complete path. A comparison with four operands remains four ordered obligations during retrieval, prompt construction, answer generation, and evaluation. A shared record may support several obligations, but physical deduplication does not merge their logical ownership. The trace records stage-specific outcomes for planning, retrieval, temporal compatibility, allocation, grounding, and finalization.

\subsection{GTCC Construction and Deferred Semantic Resolution}

Raw earnings-call transcripts are not retrieval records. They contain narrative text, inconsistent surface forms, mixed temporal expressions, and values whose source period can differ from the period they describe. Directly embedding this material would preserve transcription noise while leaving entity, metric, period, role, basis, and provenance implicit. GTCC preprocessing converts the source corpus into validated temporal records before retrieval begins.

The construction path has eight stages:
\begin{enumerate}
\item document intake;
\item text and metadata extraction;
\item structural cleaning;
\item temporal normalization;
\item record construction;
\item stable-identity assignment;
\item retrieval-text serialization;
\item embedding generation and validation.
\end{enumerate}

Document intake preserves source-document boundaries. Parsing extracts evidence text, document identity, company context, source timestamps, temporal expressions, subjects, properties, values, units, bases, scopes, roles, targets, provenance, and relation fields. Structural cleaning removes unusable representations and standardizes field encodings. It does not choose which semantically distinct observation is correct.

This distinction defines the preprocessing contract. \textbf{Design choice:} GTCC cleans representation but defers meaning resolution. Entity names, period expressions, units, field formats, and metadata structures are normalized so equivalent forms can be retrieved consistently. Reported results, revisions, historical states, and forward-looking statements remain separate when they represent different source states or temporal roles.

GTCC therefore acts as a version-preserving evidence archive. A pipeline that stores only one selected value can erase an earlier report, later revision, or guidance statement needed by a future question. GTCC retains those observations with their temporal and provenance metadata. The question later selects the record that matches its requested entity, period, role, basis, and scope.

Each record receives a deterministic stable identifier. Stable identity supports repeatable builds, candidate merging, deduplication, tracing, and answer references. It also prevents two records with similar text from becoming indistinguishable after retrieval. The builder records provenance before embedding so every selected record can be traced back to its source document and extraction lineage.

Each record carries valid time and transaction/source time. Valid time states when the observation applies. Transaction/source time anchors the source state in which the observation was recorded. Target-period fields separately represent statements whose source period differs from the period they describe, such as guidance issued in one quarter for another quarter.

The record serializer converts normalized fields into retrieval text without removing the structured record. Dense retrieval uses the serialized text. Compatibility checks and grounding continue to use the structured fields, stable identity, temporal coordinates, and provenance. This separation prevents the embedding representation from becoming the only surviving form of the evidence.

Row validation checks stable identity, serialization, required field structure, parseability, and provenance boundaries. Embedding validation checks record count, unique identity coverage, vector count, dimensionality, malformed payloads, and rows with failure markers.

Gold answers and gold evidence lists remain outside GTCC construction and embedding preparation. The corpus builder receives source documents and structural metadata, not benchmark targets. This boundary prevents benchmark answers from entering retrieval through preprocessing.

GTCC is graph-structured. Records retain relation fields, linked record identifiers, temporal connections, document membership, and provenance. These links organize related observations across the corpus. Section IV-D defines how the evaluated path retrieves and expands candidates over these records.

Table~\ref{tab:gtcc-record-groups} summarizes the record groups used at runtime.

\begin{table*}[t]
\caption{Main GTCC Record Groups}
\label{tab:gtcc-record-groups}
\centering
\footnotesize
\begin{tabular}{@{}p{0.18\textwidth}p{0.40\textwidth}p{0.34\textwidth}@{}}
\toprule
Record group & Main contents & Runtime purpose \\
\midrule
Stable identity & GTCC record ID, source-document ID, deterministic builder identity & Repeatable construction, merge, deduplication, tracing, and references \\
Retrieval text & Normalized evidence text and serialized retrieval fields & Dense indexing and slot-conditioned retrieval \\
Semantic fields & Subject, property, value, unit, basis, and scope & Entity, metric, value, and accounting compatibility \\
Temporal fields & Valid-time interval, transaction/source time, source period, target period & Reported, historical, revised, and forward-target resolution \\
Role fields & Temporal role, target kind, statement type & Separation of reported results, guidance, and other temporal uses \\
Graph fields & Relation type, linked record IDs, document membership & Graph-structured organization and relational context \\
Provenance & Source location, transcript metadata, extraction lineage & Evidence audit and source reconstruction \\
Validation fields & Field-presence indicators, parse status, and quality checks & Rejection of malformed representations without semantic collapse \\
\bottomrule
\end{tabular}
\end{table*}

GTCC moves question-specific semantic resolution after corpus construction. Preprocessing produces clean, addressable, temporally explicit evidence. The resolver later decides which preserved observation satisfies each obligation. This boundary cleans the corpus without deleting temporal alternatives.

\subsection{TaskSpec Planning and Obligation Validation}

The planning stage receives $q$ and returns a validated TaskSpec $\mathcal{T}(q)$. It identifies entities, metrics or properties, periods, temporal roles, requested operation, output shape, value constraints, and required slots. The stage decides whether the question produces an ordered slot plan, a terminal slotless decision, or a controlled planning failure.

The parser first produces a structured scope plan. Canonicalization normalizes entity names, metric forms, period expressions, role labels, and value constraints without changing the requested meaning. The planner then converts the normalized structure into the ordered evidence obligations in \eqref{eq:ordered-plan}. When the requested output shape requires combinations across entities, metrics, or periods, it expands only those required combinations into explicit slots.

Validation checks that every slot has a stable index and the fields required by its operation. A comparison must expose every operand needed by the comparison. An enumeration must retain every requested member. The output shape must agree with slot order so the answer stage cannot silently reorder or omit cells.

A transient subquery list is insufficient because slot identity cannot be verified after retrieval ends. TaskSpec slots persist through candidate ownership, prompt allocation, answer references, and evaluation. The planner therefore returns the complete TaskSpec rather than only retrieval strings. Terminal and slotless branches remain explicit so they do not enter strict slot-coverage calculations.

\subsection{Per-Slot Retrieval and Controlled Candidate Expansion}

The retrieval stage receives $q$, a validated obligation $E_i$, and the GTCC embedding index. It returns a slot-local merged candidate pool $\widetilde{C}_i$. The stage decides whether the current pool contains enough compatible evidence for the slot or whether that slot requires bounded expansion.

Each slot receives its own rendered query $u_i=g(q,E_i)$. The rendering contains the original question and the slot's entity, property, interval, temporal role, target kind, and value constraints. Exact normalized dense scoring compares the query embedding with all validated GTCC record embeddings. Per-slot retrieval keeps candidate ownership separate across entities, metrics, and periods.

The initial candidate budget is 10 records per slot. Primary candidates come from the first slot query. Retry candidates come from later expansion rounds. Alias candidates come from alternate slot-local surface forms tied to the same obligation. Every source remains attached to the same slot owner.

The system merges these sources and removes duplicate physical records by stable GTCC identifier. Compatibility-aware deterministic ordering places compatible candidates before unresolved and incompatible candidates. Dense similarity and stable identity resolve later ties.

A slot is weak when its current pool contains fewer compatible records than the protected minimum defined in Equations~\eqref{eq:protected-coverage}--\eqref{eq:protected-minimum-feasibility}. The system expands only that slot through candidate budgets of 15, 20, and 25. Each expansion repeats retrieval, source merging, stable-ID deduplication, compatibility checks, and deterministic ordering. Expansion stops when the slot resolves or reaches the maximum budget.

Controlled candidate expansion operates directly over GTCC. Every expansion round searches the same normalized GTCC embedding matrix with a larger slot-local budget, returns GTCC records, merges them by stable GTCC identity, and preserves their structured temporal, semantic, provenance, and field-presence metadata for compatibility control and trace construction. GTCC therefore supplies the indexed record space and evidence identity used by expansion and downstream resolution.

The frozen scoring path expands the candidate view over this graph-structured corpus; it does not move through adjacency edges. Graph links preserve relations, temporal connections, document membership, and provenance for organization, inspection, and trace reconstruction, while exact dense retrieval supplies candidate motion. A slot that remains unresolved after the final expansion returns a controlled retrieval-underfill state rather than borrowing evidence from another slot.

\subsection{Temporal and Semantic Compatibility Control}

The compatibility stage receives $\widetilde{C}_i$ and obligation $E_i$. It returns the resolved evidence set $R_i$ and a diagnostic state for every rejected or unresolved candidate. The stage decides whether each candidate can support the slot, not merely whether its text resembles the question.

Entity and property checks establish that the candidate concerns the requested subject and metric. Basis and scope checks distinguish values reported under different accounting bases, units, segments, or geographic scopes. Signal checks verify that the record contains the required value or statement type. These decisions implement the compatibility contract in Equations~\eqref{eq:compatibility-product}--\eqref{eq:temporal-compatible}.

Temporal compatibility depends on the requested role. Reported results use exact-period or valid-time overlap checks according to the obligation's temporal precision. Forward-looking evidence must match the role, target kind, and target period rather than the source quarter alone. A second-quarter statement about third-quarter guidance and a third-quarter reported result may share an entity and metric, but they satisfy different obligations.

The stage preserves three ordered states: compatible, unresolved because required metadata is absent, and incompatible. Missing metadata receives a finite intermediate penalty rather than being treated as confirmed compatibility or confirmed rejection. The penalty relation and lexicographic key in Equations~\eqref{eq:compatibility-penalty}--\eqref{eq:candidate-key} apply these states before dense similarity. Stable GTCC identity breaks exact ties.

No learned reranker appears in this path. Dense similarity measures representational relevance. Compatibility rules decide whether the candidate can satisfy the evidence contract. Keeping these signals separate makes the ordering decision traceable.

Evidence resolution follows Equations~\eqref{eq:resolved-evidence}--\eqref{eq:trace-complete}. A slot resolves only when at least one compatible record remains. A slot-bearing question is trace-complete only when every required slot resolves.

\subsection{Slot-Preserving Allocation and Evidence Registry}

The allocation stage receives the ordered resolved sets $R_1,\ldots,R_{n_q}$ and the physical prompt budget $B$. It outputs logical slot-to-record assignments, a physically deduplicated evidence context, and an evidence registry. The stage decides which compatible records enter the answer prompt while applying the protected minimum to each feasible slot.

Allocation uses two phases. The first phase visits feasible slots in stable round-robin order and assigns their protected minimum when the physical budget permits. The second phase spends the remaining budget according to candidate order and unresolved evidence need. A budget that cannot satisfy every protected minimum returns a controlled budget failure before answer generation.

Logical ownership and physical rendering remain different objects. If one GTCC record supports two slots, the logical registry stores both ownership links. The physical prompt contains that record once and charges its rendered size once. This implements the allocation contract in Equations~\eqref{eq:logical-allocation}--\eqref{eq:physical-logical-cardinality}.

Every logical assignment receives a stable slot-local reference such as \texttt{E1:C001}. The registry maps that reference to the GTCC stable ID, physical prompt position, owning slot, and compatibility diagnostics. Answer generation sees compact references, while grounding can reconstruct the exact physical evidence and verify ownership.

A globally ranked prompt can spend the context budget on one slot. The allocator therefore assigns the protected minimum to each feasible slot before adding optional evidence. Physical deduplication recovers prompt space without collapsing the obligations that share a record.

\subsection{Structured Answering, Grounding, and Bounded Correction}

The answer stage receives the validated TaskSpec, the physical evidence context, and the logical evidence registry. It returns ordered answer components containing a slot index, value, evidence references, and status. The stage decides whether each component is supported, unavailable, ambiguous, or disputed.

The answer schema follows the TaskSpec order. Direct extraction returns the required value. Enumeration returns one component for every requested member. Comparison and aggregation retain their supporting operands before producing the requested result. A slot cannot disappear merely because another component is easier to answer.

Grounding resolves every cited reference through the evidence registry. It checks that the reference exists, belongs to the component's slot, and points to evidence included in the physical context. Numeric checks normalize unit, scale, percentage, currency, basis points, and reporting basis before comparison. Categorical values use canonical agreement, while textual values require support from the cited evidence.

Cross-slot substitution fails grounding even when the cited record appears elsewhere in the prompt. Under this rule, a value for $S_i$ cannot borrow evidence assigned only to $S_j$. The answer must also satisfy the operation and output shape defined by the TaskSpec. These checks implement Equations~\eqref{eq:structured-answer}--\eqref{eq:strict-support}.

A component that fails grounding may enter one focused correction. The correction prompt contains the disputed slot, its allowed evidence, the failed checks, and the unchanged supported components. The answer model may change only the disputed component.

After correction, the same grounding contract runs again. A supported component is accepted. An unresolved component receives a deterministic unavailable or ambiguous status rather than an unsupported value. Final rendering converts the structured payload into the benchmark-facing answer while retaining the complete trace.

\subsection{Algorithms}
Algorithms~\ref{alg:planning-validation}--\ref{alg:grounding-correction-finalization} state the planning, retrieval, allocation, and finalization contracts.

\begin{chronoragalgorithm}[t]{Ordered Evidence-Obligation Planning and Validation}
\label{alg:planning-validation}
\begin{algorithmic}[1]
\Require question $q$
\Ensure validated TaskSpec $\mathcal{T}(q)$, terminal decision, or planning failure
\Statex \textbf{Invariant:} every slot has one stable index and one semantic obligation
\State Parse $q$ into entities, properties, periods, roles, operation, and output shape.
\State Canonicalize names, period expressions, role labels, and value constraints.
\If{$q$ satisfies a validated terminal condition}
\State \Return the slotless decision.
\EndIf
\State Expand only the combinations required by the requested output shape.
\State Assign stable slots $S_1,\ldots,S_{n_q}$ without changing operand order.
\State Validate required fields, operation arity, slot uniqueness, and output shape.
\If{validation fails}
\State \Return a controlled planning failure.
\EndIf
\State \Return $\mathcal{T}(q)$ = (operation, output shape, ordered plan).
\end{algorithmic}
\vspace{4pt}
\hrule
\vspace{4pt}
The algorithm terminates after one path comprising parsing, canonicalization, obligation construction, and validation. Retrieval does not begin before the complete slot plan exists.
\end{chronoragalgorithm}

\begin{chronoragalgorithm}[t]{Per-Slot Retrieval and Controlled Candidate Expansion}
\label{alg:per-slot-retrieval}
\begin{algorithmic}[1]
\Require question $q$, obligation $E_i$, GTCC index
\Ensure resolved set $R_i$ or retrieval-underfill state
\Statex \textbf{Invariant:} every candidate remains owned by slot $S_i$
\State Render the slot-conditioned query $u_i$ from $q$ and $E_i$.
\For{$k$ in [10, 15, 20, 25]}
\State Retrieve the exact dense top-$k$ candidate view.
\State Add slot-local primary, retry, and alias candidates available for $S_i$.
\State Merge candidates and deduplicate by stable GTCC record ID.
\State Evaluate semantic and temporal compatibility.
\State Sort with the deterministic compatibility-aware key.
\If{the protected minimum is satisfied}
\State \Return $R_i$.
\EndIf
\EndFor
\State \Return the final $R_i$ with a controlled retrieval-underfill diagnostic.
\end{algorithmic}
\vspace{4pt}
\hrule
\vspace{4pt}
The fixed expansion sequence bounds retrieval to four candidate views. The algorithm expands one weak slot without increasing the budgets of slots that have already resolved.
\end{chronoragalgorithm}
\clearpage

\begin{chronoragalgorithm}[t]{Two-Phase Slot-Preserving Allocation}
\label{alg:slot-preserving-allocation}
\begin{algorithmic}[1]
\Require ordered resolved sets $R_1,\ldots,R_{n_q}$, physical budget $B$
\Ensure logical registry $\mathcal{L}$, physical set $\mathcal{P}$, rendered context
\Statex \textbf{Invariant:} physical deduplication never removes logical slot ownership
\State Initialize empty logical registry $\mathcal{L}$ and physical set $\mathcal{P}$.
\State Visit feasible slots in stable round-robin order.
\For{each slot}
\State Add its next protected candidate if the physical budget permits.
\EndFor
\If{any protected minimum cannot be met}
\State \Return controlled budget failure.
\EndIf
\While{budget remains and ordered candidates remain}
\State Select the next candidate by unresolved need and slot-local order.
\State Add the slot-to-record link to $\mathcal{L}$.
\State Add the physical record to $\mathcal{P}$ only if its stable ID is not already present.
\EndWhile
\State Assign stable slot-local references and render $\mathcal{P}$ once.
\State \Return $\mathcal{L}$, $\mathcal{P}$, the evidence registry, and the rendered context.
\end{algorithmic}
\vspace{4pt}
\hrule
\vspace{4pt}
The algorithm terminates when the budget is exhausted or no eligible candidate remains. Shared evidence consumes one physical budget entry and may retain several logical owners.
\end{chronoragalgorithm}

\begin{chronoragalgorithm}[t]{Grounding, Bounded Correction, and Finalization}
\label{alg:grounding-correction-finalization}
\begin{algorithmic}[1]
\Require TaskSpec, rendered evidence context, evidence registry
\Ensure grounded structured answer and final rendered answer
\Statex \textbf{Invariant:} a component may cite only evidence owned by its slot
\State Generate ordered answer components from the TaskSpec and evidence context.
\State Validate payload structure, slot coverage, and stable evidence references.
\State Check reference ownership, value support, basis, scope, operation, and shape.
\State Mark failed components as disputed; keep supported components fixed.
\If{disputed components exist and correction has not been used}
\State Regenerate disputed components using only their slot-allowed evidence references.
\State Run the same grounding checks once more.
\EndIf
\State Finalize unresolved components as unavailable or ambiguous.
\State Render the final answer and persist the answer, registry, and trace.
\end{algorithmic}
\vspace{4pt}
\hrule
\vspace{4pt}
The correction counter bounds the algorithm to one focused correction. Finalization is deterministic once the grounded component states are known.
\end{chronoragalgorithm}
\clearpage

\subsection{Complexity Analysis}

Let $s=n_q$ be the number of required slots, $N$ the number of GTCC records, $d$ the embedding dimension, $r$ the maximum retrieval rounds, $k$ the retained candidates per slot, $M$ the merged candidates, $p$ the compatibility checks, $L$ the logical assignments, $m$ the answer components, and $T$ the selected evidence-text size. Exact dense scoring costs $O(Nd)$ per slot and retrieval round, giving a worst-case retrieval cost of $O(srNd)$. Top-$k$ retention costs $O(N\log k)$, or $O(N)$ with linear selection, while retained ordering costs $O(k\log k)$.

Stable-ID merge and deduplication cost $O(M)$ with hash-indexed identities. Compatibility evaluation costs $O(Mp)$. Allocation and registry construction cost $O(L)$, excluding evidence-text rendering. Grounding costs $O(m+T)$ because it checks each answer component and its selected evidence.

Exact dense retrieval dominates the evaluated path as $N$, $d$, or the number of expanded slots increases. The fixed candidate sequence $10\rightarrow15\rightarrow20\rightarrow25$ bounds $r\leq4$. Practical retrieval cost therefore grows mainly with corpus size, embedding dimension, and the number of slots that actually require expansion.

Physical deduplication limits repeated prompt text when one record supports several obligations. Logical registry size still records every ownership link. The two representations trade prompt efficiency against complete traceability without changing the retrieval asymptote.

\subsection{Model and Training Statement}

GTCC construction is deterministic and does not train a model. Record embeddings use the pretrained \texttt{gemini-embedding-2} model in the global location with the \texttt{Retrieval\_Query} task mode and 3,072 output dimensions. TaskSpec parsing and answer generation use \texttt{gemini-3.1-pro-preview-customtools} in the global location.

ChronoRAG-G uses no learned reranker. The frozen scoring path uses exact normalized dense retrieval, compatibility-aware deterministic ordering, and bounded slot-conditioned candidate expansion.

The evaluated pipeline received no task-specific fine-tuning and no end-to-end training on the evaluation questions.

\section{Experimental Evaluation}
\label{sec:experimental-evaluation}

ChronoRAG-G was evaluated on all 1,005 ECT-QA questions over the updated 480-transcript corpus. Table~\ref{tab:ectqa-profile} summarizes the evaluation profile. This section reports answer accuracy, evidence-resolution results, subgroup results, and comparison with published systems and the gold-evidence oracle.

\subsection{Dataset and Measures}

ECT-QA evaluates temporal question answering over earnings-call transcripts before and after a corpus update \cite{han2025ragmeetstemporalgraphs}. The source material uses narrative financial language with non-uniform entity, metric, unit, basis, and period forms. Reported results, historical observations, revisions, and forward guidance can coexist for the same company and metric. Source, target, and requested periods can differ. Questions can span several companies, metrics, or periods, so the evaluation requires coordinated evidence for every obligation rather than one isolated passage. The evaluated set contains 656 base questions and 349 new questions over 384 transcripts from 2020--2023 and 96 transcripts from 2024, for 480 transcripts in total.

The frozen GTCC and embedding index passed final validation with one embedding per record and no missing, duplicate, failure-marker, or invalid-dimension rows. The 1,005 questions contain 462 enumeration, 282 comparison, and 261 unanswerable cases. Temporal scope contains 483 single-time, 321 multi-time, and 201 relative-time questions. The evidence contract contains 882 slot-bearing questions and 123 slotless terminal cases.

We report audited answer accuracy, strict trace-derived slot coverage, micro required-slot coverage, and hybrid evidence resolution. Strict coverage requires every slot of a slot-bearing question to resolve. Micro coverage counts resolved slots across all required slots. Hybrid evidence resolution counts a question when its final answer is accepted or its required evidence trace is complete.

Conventional Hit@$k$, Recall@$k$, mean reciprocal rank (MRR), and normalized discounted cumulative gain (nDCG) evaluate candidate rankings against candidate-level relevance labels. They do not test whether every independently owned slot required by a multi-cell answer resolves after temporal and semantic compatibility control. They are therefore not used as validity measures for the slot-grounded evidence contract. Micro required-slot coverage measures obligation-level resolution, strict trace-derived coverage measures complete-question evidence resolution, and hybrid evidence resolution combines answer acceptance with complete traces. The frozen artifacts do not contain a complete population-wide candidate relevance label, so the paper does not report candidate-ranking metrics.

A row-level author audit\footnote{\href{https://docs.google.com/document/d/1EZMWNF7xYFzCh5jWwjJcnIPu8qDt9EiE/edit?usp=drivesdk}{Public ECT-QA evaluation results and verification guide}.} compared all 1,005 system outputs with the benchmark answer and recorded exact match, frozen verdict, and adjudication reason. The reported 811/1,005 result is that frozen score. Nineteen rejected rows remained under independent secondary review at the recorded freeze. Accepted rows were not reopened; under this freeze rule, secondary review can only leave the frozen score unchanged or increase it. The public evaluation artifact exposes stable question IDs, exact-match fields, frozen verdicts, and adjudication reasons; the linked guide maps each question ID to the corresponding source ECT-QA record for independent cross-reference.

All results use the frozen ChronoRAG-G system described in Section IV. The pipeline received no task-specific fine-tuning or end-to-end training. System development used the ECT-QA task structure and pipeline diagnostics; the study does not claim an untouched held-out test protocol. Only scoring used gold answers and benchmark evidence; GTCC construction, retrieval, and answer generation did not receive them.

\begin{table}[!t]
\caption{ECT-QA Evaluation Profile}
\label{tab:ectqa-profile}
\centering
\begin{tabular}{@{}lr@{}}
\toprule
Item & Count \\
\midrule
Questions & 1,005 \\
Base questions & 656 \\
New questions & 349 \\
Enumeration & 462 \\
Comparison & 282 \\
Unanswerable & 261 \\
Single-time & 483 \\
Multi-time & 321 \\
Relative-time & 201 \\
Slot-bearing & 882 \\
Slotless & 123 \\
Updated transcripts & 480 \\
GTCC records & 67,591 \\
\bottomrule
\end{tabular}
\end{table}

\subsection{Overall Results}

\begin{figure}[!t]
  \centering
  \includegraphics[width=0.98\columnwidth]{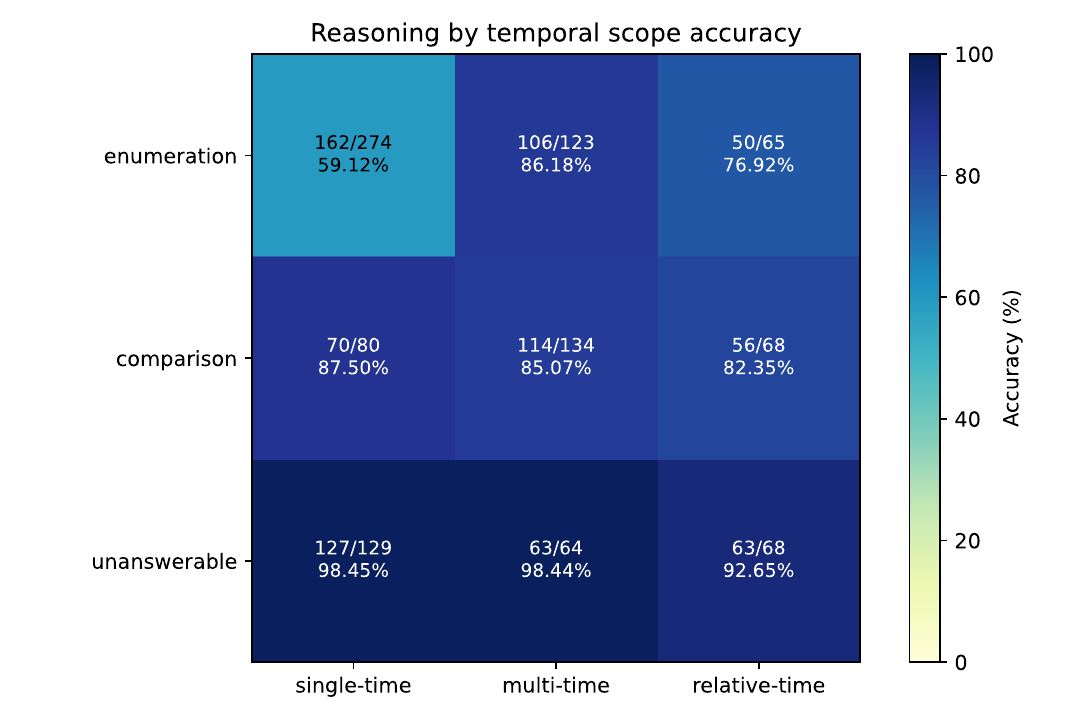}
  \caption{Audited answer accuracy by reasoning type and temporal scope. Single-time enumeration is the lowest-performing cell; multi-time accuracy reaches 88.16\%.}
  \label{fig:reasoning-temporal-heatmap}
\end{figure}

ChronoRAG-G reached \textbf{80.70\%} audited answer accuracy (95\% Wilson CI: \textbf{78.14\%--83.02\%}): 811/1,005. It reached \textbf{78.81\%} on base questions (95\% Wilson CI: \textbf{75.52\%--81.77\%}): 517/656. It reached \textbf{84.24\%} on new questions (95\% Wilson CI: \textbf{80.05\%--87.69\%}): 294/349. Fig.~\ref{fig:reasoning-temporal-heatmap} reports accuracy by reasoning type and temporal scope.

ChronoRAG-G reached \textbf{100.00\%} accuracy on new-query unanswerable questions (95\% Wilson CI: \textbf{96.34\%--100.00\%}): 101/101. It reached \textbf{68.83\%} on enumeration questions (95\% Wilson CI: \textbf{64.47\%--72.88\%}): 318/462. It reached \textbf{85.11\%} on comparison questions (95\% Wilson CI: \textbf{80.48\%--88.79\%}): 240/282. It reached \textbf{96.93\%} on unanswerable questions (95\% Wilson CI: \textbf{94.07\%--98.44\%}): 253/261.

ChronoRAG-G reached \textbf{98.66\%} micro required-slot coverage (95\% Wilson CI: \textbf{98.25\%--98.98\%}): 3,837/3,889. It reached \textbf{95.92\%} strict trace-derived slot coverage (95\% Wilson CI: \textbf{94.40\%--97.04\%}): 846/882. It reached \textbf{97.31\%} hybrid evidence resolution (95\% Wilson CI: \textbf{96.12\%--98.15\%}): 978/1,005. Table~\ref{tab:main-results} consolidates these results and intervals.

\begin{table*}[!t]
\caption{Main ChronoRAG-G Results}
\label{tab:main-results}
\centering
\begin{tabular}{@{}p{0.48\textwidth}p{0.23\textwidth}p{0.19\textwidth}@{}}
\toprule
Measure & Result & 95\% Wilson CI \\
\midrule
Audited answer accuracy & \textbf{811/1,005 = 80.70\%} & 78.14\%--83.02\% \\
Base-question accuracy & 517/656 = 78.81\% & 75.52\%--81.77\% \\
New-question accuracy & \textbf{294/349 = 84.24\%} & 80.05\%--87.69\% \\
New-query unanswerable accuracy & \textbf{101/101 = 100.00\%} & 96.34\%--100.00\% \\
Enumeration accuracy & 318/462 = 68.83\% & 64.47\%--72.88\% \\
Comparison accuracy & \textbf{240/282 = 85.11\%} & 80.48\%--88.79\% \\
Unanswerable accuracy & \textbf{253/261 = 96.93\%} & 94.07\%--98.44\% \\
Strict trace-derived slot coverage & \textbf{846/882 = 95.92\%} & 94.40\%--97.04\% \\
Micro required-slot coverage & \textbf{3,837/3,889 = 98.66\%} & 98.25\%--98.98\% \\
Hybrid evidence resolution & \textbf{978/1,005 = 97.31\%} & 96.12\%--98.15\% \\
\bottomrule
\end{tabular}
\end{table*}

\subsection{Temporal and Evidence-Resolution Analysis}

ChronoRAG-G reached \textbf{88.16\%} accuracy on multi-time questions (95\% Wilson CI: \textbf{84.17\%--91.25\%}): 283/321. It reached \textbf{84.08\%} on relative-time questions (95\% Wilson CI: \textbf{78.39\%--88.49\%}): 169/201. It reached \textbf{74.33\%} on single-time questions (95\% Wilson CI: \textbf{70.25\%--78.02\%}): 359/483.

ChronoRAG-G reached \textbf{59.12\%} on single-time enumeration questions (95\% Wilson CI: \textbf{53.22\%--64.78\%}): 162/274. This subgroup produced 112 of the 194 rejected answers. Multi-time and relative-time accuracy remained above 84\%.

Complete strict traces accompanied 679 accepted answers and 167 rejected answers. Fourteen accepted answers had incomplete strict traces, while 22 rejected answers had incomplete traces. These cases are not contradictory because the answer-level audit evaluates the rendered response, while strict trace completeness separately requires every reconstructed slot to contain a final trace evidence row. Slotless questions produced 118 accepted and five rejected answers.

\begin{figure}[!t]
  \centering
  \includegraphics[width=0.98\columnwidth]{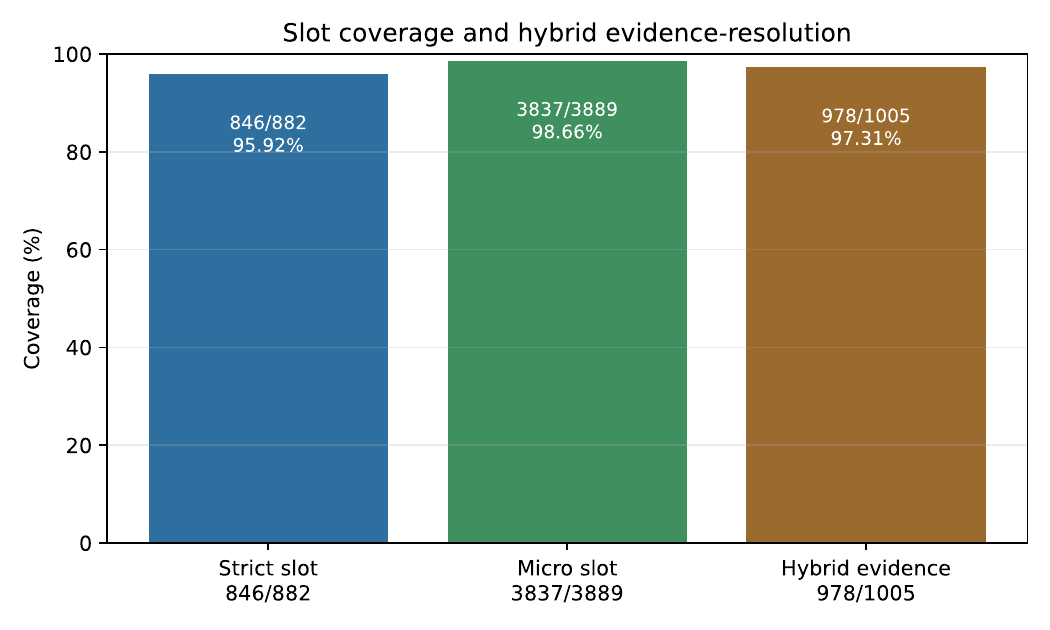}
  \caption{ChronoRAG-G resolved 3,837 of 3,889 required slots, produced complete strict traces for 846 of 882 slot-bearing questions, and reached 97.31\% hybrid evidence resolution.}
  \label{fig:slot-coverage-summary}
\end{figure}

\textbf{86.08\%} of rejected answers had complete strict traces (95\% Wilson CI: \textbf{80.51\%--90.26\%}): 167/194. The evidence path was complete for most rejected answers even though the final answer was not accepted. Fig.~\ref{fig:slot-coverage-summary} summarizes the three evidence-resolution measures.

\begin{figure}[!t]
  \centering
  \includegraphics[width=0.98\columnwidth]{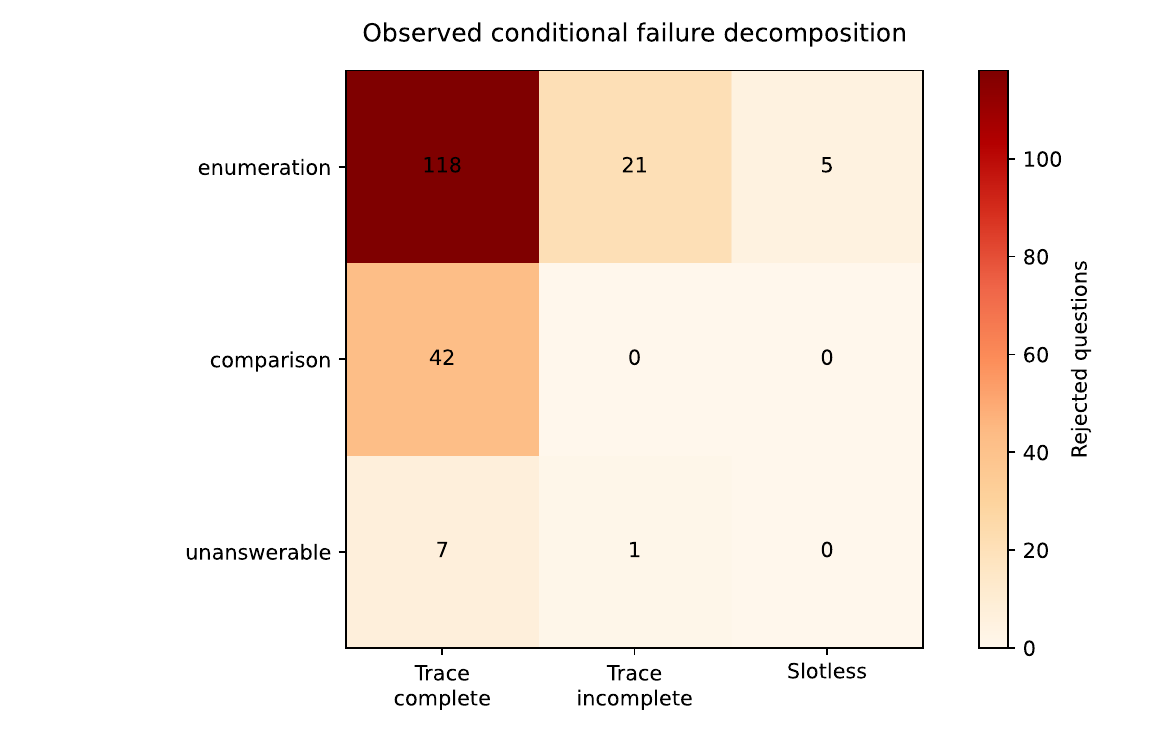}
  \caption{Rejected-answer distribution by reasoning type and trace state. Enumeration accounts for 144 rejected answers, and 167 rejected answers have complete strict traces.}
  \label{fig:failure-decomposition}
\end{figure}

Enumeration produced 144 rejected answers: 118 had complete traces, 21 had incomplete traces, and five were slotless. Comparison produced 42 rejected answers, all with complete traces. Fig.~\ref{fig:failure-decomposition} shows the rejected-answer distribution. Table~\ref{tab:evidence-answer-outcome} reports the aggregate contingency and two redacted evidence-path cases that separate complete evidence resolution from final answer construction.

\begin{table*}[!t]
\caption{Evidence Resolution and Final Answer Outcome}
\label{tab:evidence-answer-outcome}
\centering
\begin{tabular}{@{}lrrr@{}}
\toprule
Trace state & Accepted & Rejected & Total \\
\midrule
Strict trace complete & 679 & 167 & 846 \\
Trace incomplete & 14 & 22 & 36 \\
Slotless & 118 & 5 & 123 \\
Total & 811 & 194 & 1,005 \\
\bottomrule
\end{tabular}

\vspace{6pt}
{\footnotesize
\setlength{\tabcolsep}{3pt}
\renewcommand{\arraystretch}{1.08}
\begin{tabular}{@{}p{0.055\textwidth}p{0.145\textwidth}p{0.085\textwidth}p{0.22\textwidth}p{0.31\textwidth}p{0.085\textwidth}@{}}
\toprule
Case & Task & Required slots & Evidence path & Answer construction & Audit verdict \\
\midrule
A & Relative-time comparison & 4 & 4/4 slots resolved; selected evidence matched the required period and role for E1--E4 & E1--E4 supported; all required components preserved & Accepted \\
B & Single-time enumeration & 5 & 5/5 slots resolved; selected evidence matched the required period and role for E1--E5 & E2--E5 supported; E1 falsely marked unavailable despite resolved evidence & Rejected \\
\bottomrule
\end{tabular}
}

\vspace{2pt}
\begin{minipage}{0.98\textwidth}
\footnotesize
Question text, entities, values, record identifiers, candidate scores, and private trace fields are omitted from these case summaries. The cases come from the frozen audit and show the distinction between complete evidence resolution and final answer construction.
\end{minipage}
\end{table*}

\subsection{Published-System and Gold-Evidence Comparison}

Table~\ref{tab:ectqa-comparison} compares answer correctness on the ECT-QA base/updated and new/updated partitions. Published combined scores are denominator-weighted from the official partition results reported by Han et al. \cite{han2025ragmeetstemporalgraphs}. Retrieval, prompting, and adjudication protocols differ across systems, so the table reports whole-pipeline outcomes rather than controlled reimplementations.

\begin{table*}[!t]
\caption{ECT-QA Answer Accuracy and Gold-Evidence Oracle}
\label{tab:ectqa-comparison}
\centering
\begin{tabular}{@{}lccc@{}}
\toprule
System & Base / updated & New / updated & Combined \\
\midrule
LLM-GT, gold evidence & 90.2\% & 87.4\% & \textbf{89.23\%} \\
\textbf{ChronoRAG-G} & \textbf{78.81\%} & \textbf{84.24\%} & \textbf{80.70\%} \\
TG-RAG & 58.7\% & 61.7\% & 59.74\% \\
HippoRAG 2 & 39.9\% & 37.2\% & 38.96\% \\
GraphRAG & 38.0\% & 39.8\% & 38.63\% \\
LightRAG & 38.6\% & 38.2\% & 38.46\% \\
QD-RAG & 36.2\% & 40.7\% & 37.76\% \\
NaiveRAG & 36.6\% & 39.0\% & 37.43\% \\
\bottomrule
\end{tabular}
\vspace{2pt}
\begin{minipage}{0.98\textwidth}
\footnotesize
LLM denotes large language model. The source paper labels its gold-evidence condition LLM-GT; this condition is an answer-generation oracle, not a retrieval system. External combined scores are derived from the published rounded base/updated and new/updated Correct values using the 656 and 349 question denominators.
\end{minipage}
\end{table*}

The LLM-GT condition reaches 89.23\% combined answer accuracy with gold evidence. We use this result as the published gold-evidence oracle reference. ChronoRAG-G reaches 80.70\% while retrieving its own evidence, attaining 90.44\% of that oracle score.

\begin{figure}[!t]
  \centering
  \includegraphics[width=0.98\columnwidth]{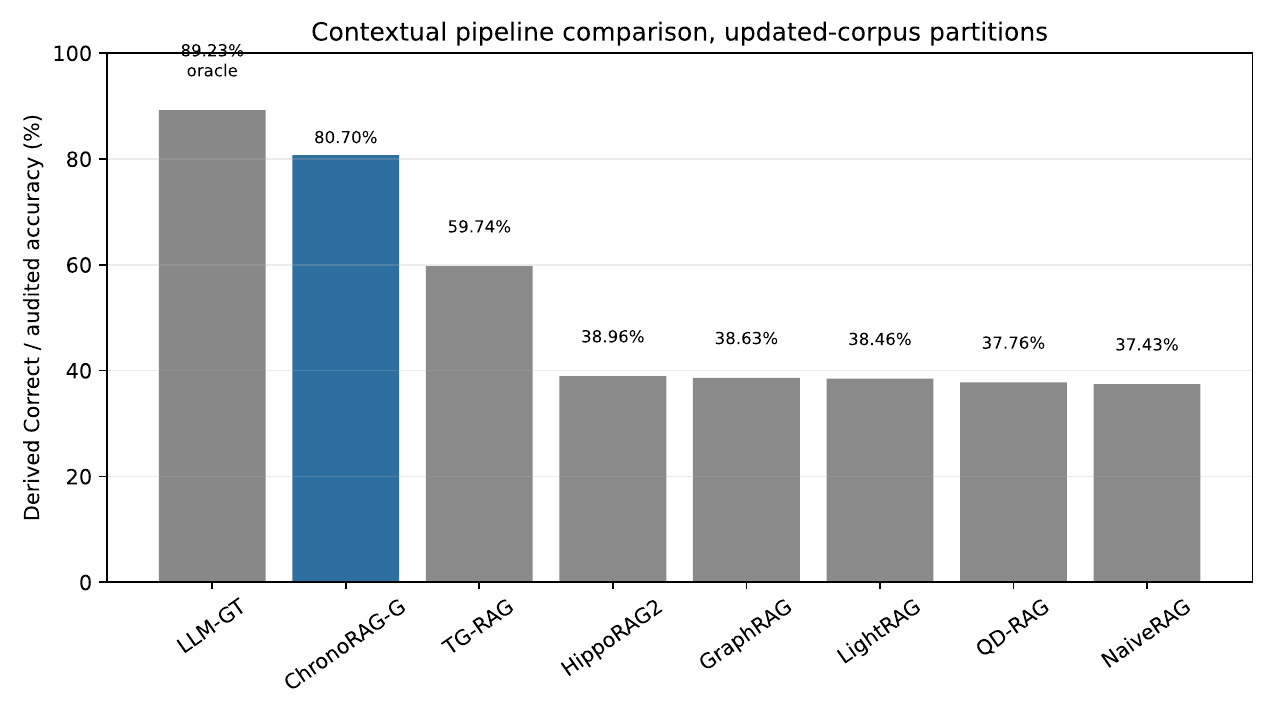}
  \caption{ECT-QA answer accuracy on the updated-corpus partitions. External combined scores are denominator-weighted derived aggregates from published rounded base/updated and new/updated Correct values; protocols differ. LLM-GT is the published gold-evidence oracle. ChronoRAG-G reaches 80.70\%, 20.95 percentage points above TG-RAG, and attains 90.44\% of the oracle score.}
  \label{fig:contextual-pipeline-comparison}
\end{figure}

TG-RAG reaches 59.74\%. ChronoRAG-G leads it by \textbf{20.95 percentage points}. The remaining published retrieval-and-answer systems range from 37.43\% to 38.96\%. Fig.~\ref{fig:contextual-pipeline-comparison} visualizes this result-level comparison.

\newpage

\section{Discussion and Limitations}
\label{sec:discussion-limitations}

\subsection{What the Results Establish}

Table~\ref{tab:main-results} shows a wider gap between answer acceptance and evidence-path completion. Complete strict traces covered 846 of 882 slot-bearing questions, while 811 of 1,005 final answers were accepted. Missing evidence was not the dominant observed failure state among rejected answers.

Multi-time and comparison questions outperformed single-time and enumeration questions in the frozen run, as shown in Fig.~\ref{fig:reasoning-temporal-heatmap}. These subgroup differences describe the complete pipeline; they do not estimate the marginal effect of obligation planning, per-slot retrieval, allocation, or grounding. The study reports no controlled component ablation. OETRA stages exchange contract-bound objects, so deleting one stage without a controlled replacement invalidates the input consumed by later stages and does not produce an interpretable variant. Controlled replacement ablations remain possible but were not completed; the trace analysis localizes observed failure boundaries without assigning marginal causal effects to individual stages.

ChronoRAG-G attained 90.44\% of the published LLM-GT gold-evidence oracle score while retrieving its own evidence. The 8.53-point gap combines retrieval and answer-generation differences.

\subsection{Enumeration and Answer-Generation Limits}

Single-time enumeration accounts for \textbf{57.73\%} of all rejected answers (95\% Wilson CI: \textbf{50.70\%--64.47\%}): 112/194. Every slot-bearing question in this subgroup requires at least three evidence obligations. The system resolves individual obligations strongly, but the answer model does not always preserve every supplied value when several obligations must be consolidated into one response. Obligation density therefore raises answer-completeness risk even when retrieval succeeds.

Complete strict traces accompanied \textbf{86.08\%} of rejected answers (95\% Wilson CI: \textbf{80.51\%--90.26\%}): 167/194. The final answer still omitted values, marked available evidence unavailable, produced an incorrect comparison, or failed to preserve all supplied values. This is the main answer-generation boundary after slot-level evidence success. The trace separates this failure from missing-candidate and temporal-resolution errors.

\subsection{Evaluation Scope}

The current evaluation is single-domain: it covers ECT-QA and earnings-call transcripts. The results establish performance for updated financial corpora with explicit temporal questions. They do not establish the same accuracy outside finance. Cross-domain transfer remains an empirical question.

The external leaderboard aligns the base/updated and new/updated query partitions. Retrieval, prompting, and adjudication protocols differ across systems. The comparison therefore reports whole-pipeline outcomes rather than identical reimplementations. The supported claim is the observed result-level gap: ChronoRAG-G reached 80.70\%, while TG-RAG reached 59.74\%.

The public release supports inspection and partial reruns, not byte-identical reproduction. It includes schemas, deterministic contract tests, synthetic execution, aggregate reconstruction, release-integrity checks, and row-level audit access; licensed data, GTCC payloads and embeddings, private prompts and traces, credentials, production internals, and provider-side behavior remain excluded.

\subsection{Deferred Semantic Resolution}

Deferred semantic resolution preserves reported values, revisions, historical states, and guidance until the question specifies the required temporal role. This prevents preprocessing from deleting an observation that later becomes relevant. The trade-off is explicit: preserving alternatives increases the burden on temporal compatibility checks and answer construction. The architecture therefore depends on reliable metadata and clear source-period/target-period handling.

A missing or incorrect temporal field can keep two semantically similar observations unresolved or assign the wrong record to a slot. Premature semantic collapse would reduce this downstream burden, but it would do so by erasing valid alternatives before the question defines which state matters. ChronoRAG-G chooses preservation and resolves the added ambiguity at question time.

\section{Conclusion and Future Work}
\label{sec:conclusion-future-work}

\subsection{Conclusion}

ChronoRAG-G treats temporal question answering as ordered evidence resolution rather than pooled passage retrieval. OETRA converts a question into stable evidence obligations, retrieves candidates per slot, applies temporal and semantic compatibility checks, preserves logical ownership during physical deduplication, and grounds each answer component in evidence owned by its slot. GTCC supports this path through 67,591 temporally explicit records with stable identity and provenance.

ChronoRAG-G reached \textbf{80.70\%} audited answer accuracy (95\% Wilson CI: \textbf{78.14\%--83.02\%}): 811/1,005. It reached \textbf{95.92\%} strict trace-derived slot coverage (95\% Wilson CI: \textbf{94.40\%--97.04\%}): 846/882. The system exceeded TG-RAG by 20.95 percentage points and attained 90.44\% of the published LLM-GT gold-evidence oracle score.

The contribution is not the absence of preprocessing, but the deliberate preservation of temporally meaningful alternatives until the question provides enough context for resolution. GTCC cleans and structures the corpus without collapsing observations that remain valid under different periods or roles. Ordered obligations then keep every required entity--metric--period cell visible through retrieval, allocation, grounding, and evaluation.

Complete traces still accompanied 167 rejected answers. The remaining headroom lies in turning resolved evidence into complete, correctly structured answers.

\subsection{Future Work}

\begin{enumerate}
\item \textbf{Explicit source-period and target-period representation.} The next record model should make three temporal objects first-class: when a statement was made, the period to which its value applies, and the period requested by the question. ChronoRAG-G already carries valid-time, source-time, and target metadata, but the full source--target--request relation should remain explicit across GTCC, TaskSpec, tracing, and grounding.

\item \textbf{Time-parameterized retrieval representations.} Period-conditioned representations or explicit temporal coordinates should separate semantically similar evidence that belongs to different temporal scopes before compatibility control. The comparison should measure whether this change reduces weak-slot expansion and temporal mismatch without lowering semantic recall.

\item \textbf{Richer end-to-end trace instrumentation.} Future traces should preserve the full state sequence:
\begin{center}
\footnotesize
\begin{tabular}{c}
planned obligation \\
$\downarrow$ \\
retrieved candidates \\
$\downarrow$ \\
temporal decision \\
$\downarrow$ \\
selected evidence \\
$\downarrow$ \\
slot allocation \\
$\downarrow$ \\
answer payload \\
$\downarrow$ \\
structured answer \\
$\downarrow$ \\
grounding \\
$\downarrow$ \\
rendered output
\end{tabular}
\end{center}
This trace would expose the exact transition at which a resolved obligation becomes omitted, disputed, or unavailable.

\item \textbf{Automated incremental GTCC updating.} Production use requires deterministic updates to normalized records, embeddings, provenance, versions, and consistency checks without rebuilding the complete corpus. Incremental updates must preserve stable record identity and keep earlier traces reconstructable after the corpus changes.

\item \textbf{Cross-domain validation.} Additional longitudinal domains should be evaluated to separate architecture components that transfer unchanged from those that require domain-specific parsing, metadata, or compatibility rules.
\end{enumerate}

\clearpage
\bibliographystyle{IEEEtran}
\bibliography{references}

\end{document}